\documentclass[11pt]{article}

\let\counterwithin\relax

\usepackage{amsmath, amsfonts, amssymb, amsthm, bm, graphicx, mathtools, enumerate,multirow}
\usepackage[sort&compress]{natbib}
\usepackage[CJKbookmarks=true,
bookmarksnumbered=true,
bookmarksopen=true,
colorlinks=true,
citecolor=blue,
linkcolor=blue,
anchorcolor=blue,
urlcolor=blue]{hyperref}
\usepackage[usenames]{color}
\usepackage[letterpaper, left=1.2truein, right=1.2truein, top = 1.2truein,
bottom = 1.2truein]{geometry}
\usepackage[ruled, lined, commentsnumbered]{algorithm2e}
\usepackage{prettyref,soul}

\usepackage{apptools} 
\usepackage{chngcntr} 
\AtAppendix{\counterwithin{lemma}{section}} 
\usepackage{tikz}
\usepackage[font=small,labelfont=bf]{caption}
\usepackage{enumitem}

\usepackage[caption=false,font=normalsize,labelfont=sf,textfont=sf]{subfig}

\usepackage{booktabs} 
\usepackage{multirow} 
\usepackage{makecell}
\usepackage{siunitx}
\usepackage{adjustbox}
\usepackage{longtable}

\theoremstyle{definition}

\newrefformat{eq}{(\ref{#1})}
\newrefformat{chap}{Chapter~\ref{#1}}
\newrefformat{sec}{Section~\ref{#1}}
\newrefformat{algo}{Algorithm~\ref{#1}}
\newrefformat{fig}{Fig.~\ref{#1}}
\newrefformat{tab}{Table~\ref{#1}}
\newrefformat{rmk}{Remark~\ref{#1}}
\newrefformat{clm}{Claim~\ref{#1}}
\newrefformat{def}{Definition~\ref{#1}}
\newrefformat{cor}{Corollary~\ref{#1}}
\newrefformat{lmm}{Lemma~\ref{#1}}
\newrefformat{lemma}{Lemma~\ref{#1}}
\newrefformat{prop}{Proposition~\ref{#1}}
\newrefformat{app}{Appendix~\ref{#1}}
\newrefformat{ex}{Example~\ref{#1}}
\newrefformat{cond}{Condition~\ref{#1}}

\usepackage{threeparttablex}
\usepackage{float}
\usepackage{listings}
\usepackage{xcolor}

\usepackage{threeparttable}
\usepackage{threeparttablex}

\lstdefinestyle{mystyle}{
	backgroundcolor=\color{backcolour},   
	commentstyle=\color{codegreen},
	keywordstyle=\color{magenta},
	numberstyle=\tiny\color{codegray},
	stringstyle=\color{codepurple},
	basicstyle=\ttfamily\footnotesize,
	breakatwhitespace=false,         
	breaklines=true,                 
	captionpos=b,                    
	keepspaces=true,                 
	numbers=left,                    
	numbersep=5pt,                  
	showspaces=false,                
	showstringspaces=false,
	showtabs=false,                  
	tabsize=2
}

\usepackage{makecell}

\usepackage[T1]{fontenc}
\usepackage[utf8]{inputenc}
\usepackage{authblk}

\title{
	Expert Learning and Aggregation for ECG Classification: Accurate Without Pre-training
}

\author[1,\#,*]{Ya Zhou}
\author[1,\#]{Mengyu Duan}
\author[2]{Xiangjie Li}
\author[1]{Zhaohong Sun}
\author[3]{Huaibing Cheng}
\author[1,*]{Jing Yuan}

\affil[1]{Department of Information Center, Fuwai Hospital,
	Chinese Academy of Medical Sciences and Peking Union Medical College,
	Beijing 100037, China}
\affil[2]{National Clinical Research Center for Cardiovascular Diseases,
	State Key Laboratory of Cardiovascular Disease, Fuwai Hospital,
	National Center for Cardiovascular Diseases,
	Chinese Academy of Medical Sciences and Peking Union Medical College,
	Beijing 100037, China}
\affil[3]{Function Test Center, Fuwai Hospital,
	National Center for Cardiovascular Diseases,
	Chinese Academy of Medical Sciences and Peking Union Medical College,
	Beijing 100037, China}

\date{}

\begin{document}
\maketitle
\def\thefootnote{\#}\footnotetext{These authors contributed equally.}
\def\thefootnote{*}\footnotetext{Corresponding authors: Jing Yuan (yuanjing@fuwai.com), Ya Zhou (zhouya@fuwai.com).}\def\thefootnote{\arabic{footnote}}

\begin{abstract}
	Deep learning has substantially advanced automated electrocardiogram (ECG) analysis, with recent approaches increasingly leveraging large-scale pretraining. However, large-scale pretraining often requires substantial training data and computational resources. In this work, we propose ELA-ECG, a two-stage framework that combines expert learning and aggregation for ECG classification without relying on large-scale pretraining. In the first stage, we develop tailored training strategies for xresnet1d-based ECG models to obtain strong ECG-specific experts. In the second stage, we develop an expert aggregation network that integrates multiple experts using dense and sparse aggregation strategies. Extensive experiments on the PTB-XL and EchoNext benchmarks, comprising 21,799 and 82,543 ECG recordings, respectively, demonstrate the effectiveness of ELA-ECG. The dense variant, with 9.6 million active parameters, achieves state-of-the-art performance among 14 recent methods on six of the seven evaluated multi-label classification tasks, while the sparse variant ranks among the top three methods with approximately 1 million active parameters. These results demonstrate the potential of expert learning and aggregation as an alternative to large-scale pretraining for effective ECG classification.

\end{abstract}

	\section{Introduction}
\label{sec:intro}
Electrocardiogram (ECG) classification is a fundamental task in cardiovascular disease screening, diagnosis, and clinical decision support \citep{somani2021deep,siontis2021artificial}. Advances in deep learning have substantially improved automated ECG analysis, enabling the detection of cardiac arrhythmias \citep{hannun2019cardiologist,ribeiro2020automatic}, structural heart diseases \citep{poterucha2025detecting}, sudden cardiac death \citep{obermeyer2026ecg}, and many other cardiovascular conditions \citep{diao2025speed}. Improving classification performance can facilitate more accurate identification of cardiac abnormalities, potentially supporting more effective clinical decision-making. However, achieving strong classification performance across diverse ECG tasks, particularly when labeled data are limited, remains challenging.

Inspired by advances in natural language processing and computer vision, large-scale pretraining has emerged as an increasingly prominent paradigm in ECG analysis \citep{coppola2024hubert,mckeen2025ecg,al-masud2026benchmarking,zhou2025enhancing,diao2025speed,moody2025foundation}. Large-scale pretraining can improve label efficiency and downstream predictive performance, including in tasks with limited labeled data \citep{al-masud2026benchmarking}. For example, \cite{li2025electrocardiogram} pretrained a model on 10,771,552 ECG recordings from the HEEDB dataset \citep{koscova2026harvard}, reporting improvements in downstream tasks such as arrhythmia detection and low left ventricular ejection fraction detection. Similarly, \cite{lin2026self} pretrained a model on 11,571,587 ECG recordings from HEEDB and MIMIC-IV-ECG \citep{PhysioNet-mimic-iv-ecg-1.0}, reporting improvements in the prediction of eight cardiovascular disease categories. \cite{khattak2026data} pretrained a model on four cohorts comprising 5,203,269 ECG recordings and reported gains of 9–40\% in downstream label prediction performance. However, large-scale pretraining depends on access to millions of ECG recordings and substantial computational resources, which may limit its feasibility in resource-constrained settings. This raises an important question: can ECG classification models achieve competitive performance without relying on large-scale pretraining?

To address this question, our approach is motivated by three considerations. First, xresnet1d-based models, which are adapted from image-based xresnet architecture \citep{he2019bag}, have demonstrated good performance in ECG classification \citep{strodthoff2020deep}, providing an effective starting point for model development. Second, prior studies have shown that ECG signals exhibit domain-specific characteristics and that carefully tailored training strategies can further improve model performance \citep{zhou2025enhancing, zhou2025bridging}. Third, ECG signals exhibit diverse and subtle morphological patterns that may be captured differently by independently trained models. Aggregating these models may therefore help leverage complementary predictive information and further improve classification performance.

Building on these considerations, we propose ELA-ECG, a two-stage Expert Learning and Aggregation framework for ECG classification. In the first stage, we develop a tailored training recipe for xresnet-based models. This stage, termed expert learning, aims to obtain stronger ECG-specific models through training strategies tailored to the characteristics of ECG signals. By applying the same training recipe with different random initializations, we obtain multiple independently trained experts. In the second stage, these experts are used to initialize an aggregation network, whose parameters are jointly optimized to integrate information from the experts. We investigate two aggregation strategies: dense aggregation, which activates all experts, and sparse aggregation, which selectively activates a subset of experts.

\begin{figure*}[!t]
	\centering
	
	\subfloat[\label{fig:intro_ptb}]{
		\includegraphics[width=0.48\textwidth]
		{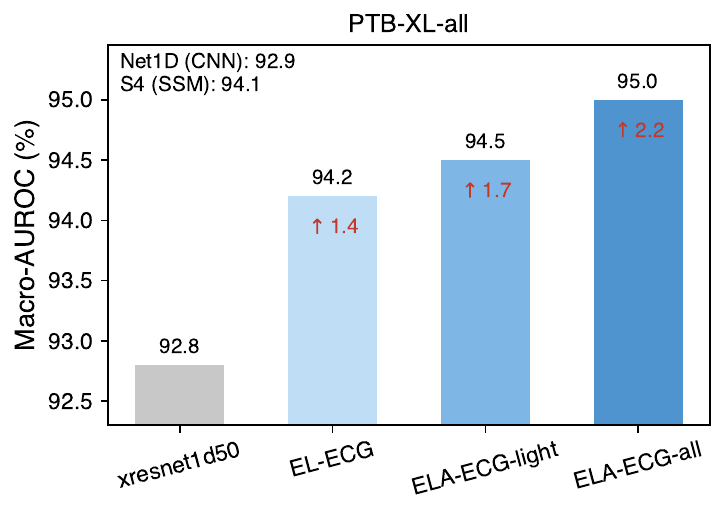}
	}
	\subfloat[\label{fig:intro_echo}]{
		\includegraphics[width=0.48\textwidth]
		{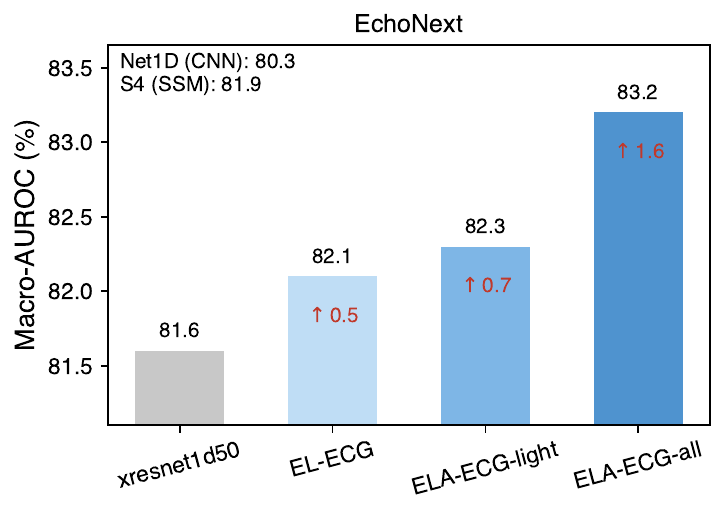}
	}
	
	\caption{
		Performance comparison of ECG classification methods on the official test sets of the PTB-XL dataset (71 ECG interpretation labels) and the EchoNext dataset (11 structural heart disease labels). Results for the Net1D and S4 baselines are adopted from \cite{al-masud2026benchmarking}. For xresnet1d50 and the proposed methods (EL-ECG, ELA-ECG-light, and ELA-ECG-all), results are averaged over ten random seeds.
	}
	\label{fig:intro_performance}
\end{figure*}

Despite not relying on large-scale pretraining, ELA-ECG achieves strong ECG classification performance on two benchmarks: PTB-XL (21,799 ECG recordings) \citep{wagner2020ptb} and EchoNext (82,543 ECG recordings) \citep{elias2025echonext}. Figure \ref{fig:intro_performance} illustrates the gains achieved by its two stages. On PTB-XL, expert learning increases test macro-AUROC from 92.8\% to 94.2\% across 71 interpretation labels, while on EchoNext, it improves test macro-AUROC from 81.6\% to 82.1\% across 11 structural heart disease labels. Building on these gains, expert aggregation further improves classification performance. The sparse variant, ELA-ECG-light, achieves additional gains over xresnet1d50 with a comparable number of active parameters (approximately 1 million). The dense variant, ELA-ECG-all, achieves test macro-AUROCs of 95.0\% on PTB-XL and 83.2\% on EchoNext, establishing state-of-the-art performance on both benchmarks with 9.6 million parameters. It outperforms previously reported methods pretrained on ECG datasets containing 174,000 to 10.7 million recordings, whose models have 3.8 million to 97.2 million parameters \citep{al-masud2026benchmarking}.

The main contributions of this work are summarized as follows:
\begin{itemize}
	\item \textbf{Pre-training-free ECG classification.} We demonstrate that competitive, and in some cases state-of-the-art, ECG classification performance can be achieved without large-scale pre-training through tailored training strategies and expert collaboration.
	
	\item \textbf{A new modeling framework.} We propose ELA-ECG, a two-stage expert learning and aggregation framework, and demonstrate its effectiveness across five CNN-based models of different scales.
	
	\item \textbf{Strong performance.} Extensive evaluations on the PTB-XL and EchoNext benchmarks demonstrate the effectiveness of ELA-ECG. ELA-ECG-all, with 9.6 million active parameters, achieves state-of-the-art performance in 6 out of 7 evaluated multi-label classification tasks among 14 recent methods, including those pretrained on large-scale ECG datasets, while ELA-ECG-light achieves top-three performance with approximately 1 million active parameters, among the lowest in the comparison.
\end{itemize}

\section{Related Work}

\subsection{Deep Learning for ECG Classification}
ECG classification encompasses both conventional interpretation tasks, in which diagnostic findings can be identified by clinicians according to established guidelines \citep{joglar20242023}, such as cardiac arrhythmia detection \citep{hannun2019cardiologist,ribeiro2020automatic}, and emerging tasks that identify cardiovascular conditions not readily apparent from conventional ECG interpretation \citep{somani2021deep,siontis2021artificial}, such as structural heart diseases \citep{poterucha2025detecting}, sudden cardiac death \citep{obermeyer2026ecg}, and other cardiovascular conditions \citep{diao2025speed}. Deep learning can automatically learn discriminative features from ECG signals, making it suitable for both types of tasks. Recent advances in deep learning have led to substantial progress in ECG classification \citep{coppola2024hubert,mckeen2025ecg,al-masud2026benchmarking,zhou2025enhancing,diao2025speed,moody2025foundation}. Various neural architectures have been adapted to ECG analysis, including convolutional neural networks (CNNs) \citep{hong2020holmes,strodthoff2020deep}, Transformers \citep{na2024guiding,kim2024learning}, and state-space models (SSMs) \citep{mehari2023towards,zhang2023effectively}. CNNs were among the first deep learning architectures to be extensively investigated for ECG classification and remain widely used in this field \citep{hannun2019cardiologist,ribeiro2020automatic,strodthoff2020deep,li2025electrocardiogram}. We therefore first investigate the proposed ELA-ECG framework using CNN-based models as backbones to establish its effectiveness.

\subsection{Large-scale Pre-training}

Pre-training has become a major paradigm in natural language processing (NLP) \citep{devlin2019bert,radford2018improving} and computer vision \citep{he2021masked,bao2021beit}. The success of scaling laws \citep{kaplan2020scaling,hoffmann2022training} has further motivated efforts to scale up pre-training in medical domains, including ECG analysis \citep{li2025electrocardiogram,lin2026self,khattak2026data}. Various pre-trained ECG models have been developed using different learning paradigms, including self-supervised approaches such as ECG-JEPA \citep{kim2024learning}, ST-MEM \citep{na2024guiding}, HuBERT-ECG \citep{coppola2024hubert}, ECG-FM \citep{mckeen2025ecg}, ECG-CPC \citep{al-masud2026benchmarking}, and MT-ECG \citep{zhou2025enhancing}, as well as weakly supervised or supervised approaches such as MERL \citep{liu2024zero}, ECGFM-KED \citep{tian2024foundation}, and ECGFounder \citep{li2025electrocardiogram}. These models have demonstrated promising performance across a range of ECG analysis tasks. However, their pre-training datasets range from 174,000 to more than 10 million ECG recordings, potentially requiring substantial computational resources and access to large-scale datasets. These requirements can pose challenges in resource-constrained settings. Therefore, we explore an alternative approach that aims to achieve competitive ECG classification performance without relying on large-scale pre-training.

\subsection{Training Recipes and Model Aggregation}

Training recipes play an important role in deep learning, particularly when adapting models to different domains \citep{he2021masked,xiao2023delving}, but their contributions have received relatively limited attention. In ECG analysis, \cite{zhou2025enhancing} demonstrated that appropriate training recipes can substantially improve the performance of a given architecture in self-supervised learning. Similarly, \cite{zhou2025bridging} showed that tailored training recipes can improve the fine-tuning performance of both CNN-based and Transformer-based ECG foundation models, with gains of up to 8.9 percentage points in macro-AUROC on the PTB-XL benchmark. These findings highlight the importance of training recipes for improving ECG model performance. Motivated by these results, we develop a tailored training recipe for xresnet-based ECG models, using an architecture adapted from image-based xresnet \citep{he2019bag}.

Model aggregation provides another approach to improving predictive performance by combining information from multiple models. Existing approaches include traditional ensemble methods \citep{strodthoff2020deep} and mixture-of-experts (MoE) architectures \citep{shazeer2017outrageously,fedus2022switch}. Traditional ensembles combine predictions from multiple models to exploit their complementary strengths. For example, \cite{strodthoff2020deep} investigated an averaging ensemble of seven models for ECG classification. In contrast, MoE architectures combine expert models through a gating mechanism that determines how their outputs contribute to predictions. Despite their widespread use in other deep learning applications, MoE approaches remain relatively underexplored in ECG classification benchmarks. These observations motivate the investigation of a framework that combines tailored training recipes with expert learning and aggregation for ECG classification.

\section{Methods}
\subsection{Overview}
\begin{figure*}[!t]
	\centering
	\includegraphics[width=\textwidth,trim=0 8bp 0 0,clip]{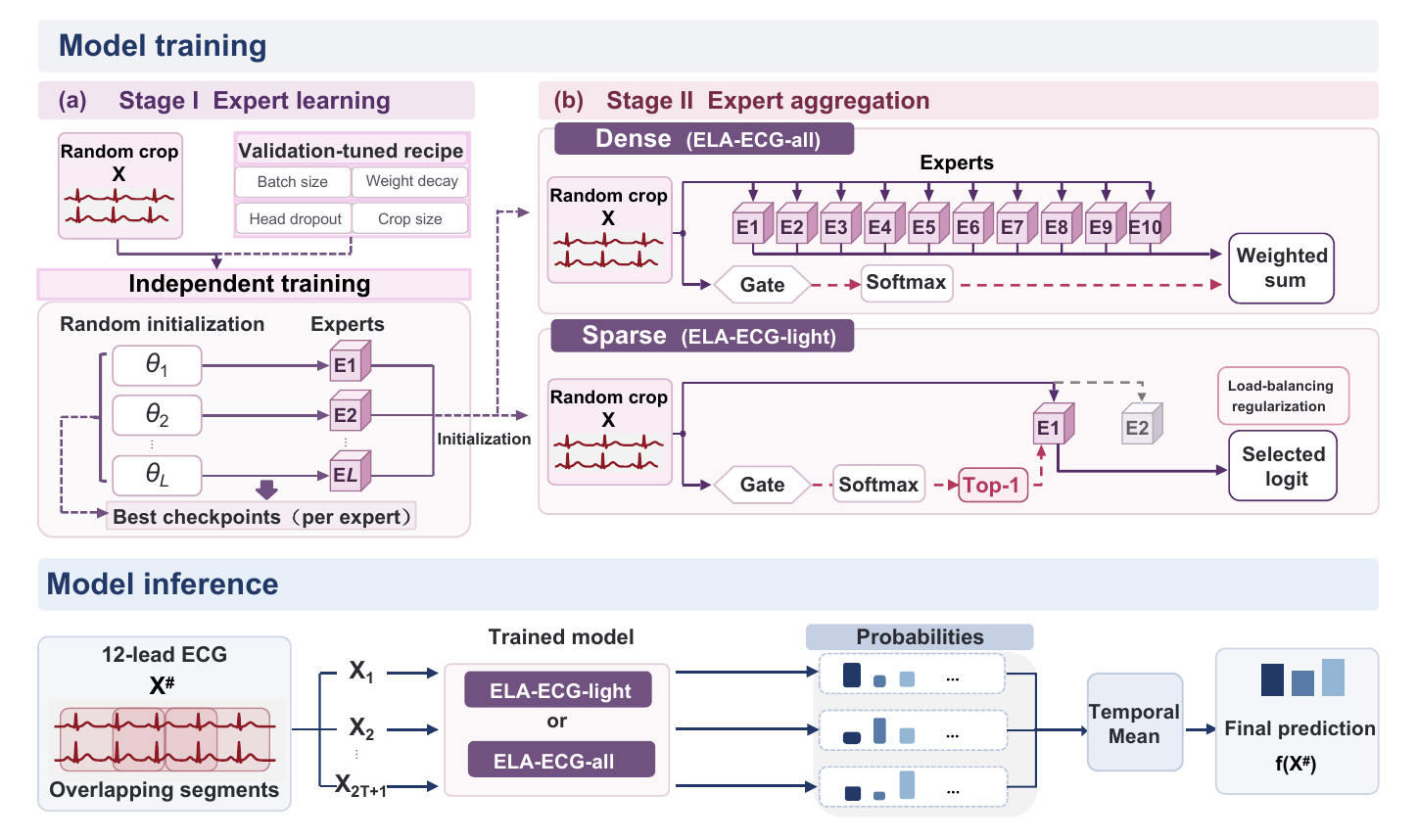}
	\par
	\caption{\textbf{Overview of the proposed ELA-ECG framework.} Stage I (Expert learning): Multiple experts are independently trained from scratch on randomly cropped ECG segments using a validation-tuned training recipe and different random initializations. The best checkpoint of each expert is retained based on validation performance. Stage II (Expert aggregation): The retained checkpoints initialize the expert networks, which are jointly optimized with the gating network. ELA-ECG-all computes a weighted sum of logits from all ten experts, whereas ELA-ECG-light selects one of two experts based on the highest gating score. Model inference: The full-length ECG is divided into overlapping temporal segments, whose prediction probabilities are obtained through expert aggregation and sigmoid activation and averaged to yield ECG-level multi-label predictions.}
	\label{fig:ela_ecg_framework}
\end{figure*}

As illustrated in Fig.~\ref{fig:ela_ecg_framework}, the proposed ELA-ECG framework performs unified aggregation over temporal segments and multiple experts for ECG classification without relying on large-scale pretraining. The model is trained in two consecutive stages. The first stage learns multiple strong and diverse experts using a tailored training recipe, while the second stage optimizes their aggregation through dense and sparse strategies. During inference, the trained aggregation model integrates predictions across overlapping temporal segments to obtain ECG-level multi-label predictions. 

\subsection{Framework}
Let $\mathbf{X}^\sharp \in \mathbb{R}^{K \times Q}$ denote a standard ECG signal, where $K$ and $Q$ represent the number of leads and temporal samples, respectively. We partition the signal along the temporal dimension into overlapping segments:
\begin{equation}
	\label{def:segments}
	\mathbf{X}_1, \cdots, \mathbf{X}_{2T+1},
\end{equation}
where each segment $\mathbf{X}_t \in \mathbb{R}^{K \times Q'}$ is obtained by a sliding window with length $Q'$ and stride $[Q'/2]$. We define an expert model as
\[
\mathbf{b}(\mathbf{X}_t; \theta_l) \in \mathbb{R}^{q}, \quad l=1,\ldots,L,
\]
where $q$ is the number of classes and $\theta_l$ denotes the parameters of the $l$-th expert. To combine predictions from different experts and segments, we introduce a lightweight gating function
\[
\mathbf{g}(\mathbf{X}_t; \gamma) = (g_1(\mathbf{X}_t;\gamma), \cdots, g_L(\mathbf{X}_t;\gamma))^\top \in \mathbb{R}^L,
\]
where $g_l(\mathbf{X}_t;\gamma) \ge 0$ and $\sum_{l=1}^{L} g_l(\mathbf{X}_t;\gamma) = 1$.
The prediction model is defined by aggregating expert outputs across both segments and experts:
\begin{equation}
	\label{def:agg_model}
	\mathbf{f}(\mathbf{X}^\sharp) = \frac{1}{2T+1}
	\sum_{t=1}^{2T+1}
	\sigma \left \{  \sum_{l=1}^{L}
	g_l(\mathbf{X}_t;\gamma)\,
	\mathbf{b}(\mathbf{X}_t;\theta_l) \right \},
\end{equation}
where $\sigma (\cdot)$ denotes the sigmoid function. This model performs unified aggregation over multiple temporal segments and multiple experts. When $L=1$, the model reduces to a segment-level aggregation framework as in prior ECG classification and related models \citep{strodthoff2020deep, mehari2023towards, al-masud2026benchmarking}. When $T=0$, the model degenerates to a weighted ensemble of experts without temporal segmentation, where predictions are obtained by aggregating expert outputs over the entire signal \citep{jacobs1991adaptive, jordan1994hierarchical}.

We consider two variants of the proposed model, including a dense variant, where all experts are aggregated, and a sparse variant, where only a single expert is selected to contribute to the final prediction.

\subsection{Expert Learning and Aggregation}
\label{subsec:el_agg}
The proposed framework is trained in two consecutive stages, namely expert learning and expert aggregation.

\subsubsection{Stage I: Expert Learning}

In the first stage, each expert is trained independently using the average binary cross entropy (BCE) loss with different random initializations. Although all experts share the same backbone architecture, independent optimization allows them to converge to different local optima, thereby introducing prediction diversity. During training, one temporal segment $\mathbf X \in \mathbb{R}^{K \times Q'}$ is randomly cropped from each ECG recording by uniformly sampling its starting position, following the strategy in \cite{strodthoff2020deep}. This random cropping strategy exposes each expert to diverse local temporal contexts and serves as a simple yet effective data augmentation technique. After each training epoch, the expert is evaluated on the validation set using the full ECG recording, where the prediction probabilities are obtained by averaging the probabilities over all temporal segments defined in \eqref{def:segments}. 
The checkpoint achieving the best validation performance is retained for each expert.

To obtain strong experts, we first identify an effective training recipe for the adopted backbone. Motivated by recent studies \citep{zhou2025enhancing, zhou2025bridging}, which show that appropriate training strategies and regularization can substantially improve ECG classification performance, we investigate several hyperparameters, including the batch size, weight decay, crop size, and head dropout rate. Their optimal values are selected according to the validation performance and are subsequently adopted for training all experts.

\subsubsection{Stage II: Expert Aggregation}
In the second stage, the aggregation model
is optimized using the average binary cross-entropy loss.
The expert networks are initialized from the best-performing checkpoints obtained in Stage I, while the gating network is randomly initialized. During training, the input segment $\mathbf X$ is randomly cropped from each ECG recording by uniformly sampling its starting position, following the same strategy as in Stage I. For the dense variant, only the classification loss is used for optimization. For the sparse variant, we additionally introduce a load-balancing regularization:
\begin{equation}
	\label{def:reg}
	\frac{\lambda L}{B^2}
	\sum_{l=1}^{L}
	\left\{
	\sum_{i=1}^{B}
	\mathbb{I}
	\{\arg\max_j g_j(\mathbf X_i;\gamma)=l\}
	\right\}
	\left\{
	\sum_{i=1}^{B}g_l(\mathbf X_i;\gamma)
	\right\}.
\end{equation}
where $B$ denotes the batch size, $\{\mathbf X_i\}_{i=1}^{B}$ represents a mini-batch, and $\lambda$ controls the regularization strength. Adapted from the sparse mixture-of-experts framework \citep{fedus2022switch}, this regularization encourages a more balanced routing distribution among experts.

After each training epoch, the aggregation model is evaluated on the validation set, where each ECG recording is evaluated by averaging the prediction probabilities over all temporal segments defined in \eqref{def:segments}. Specifically, the prediction probability of a sample $\mathbf X^\sharp$ is computed using \eqref{def:agg_model}. The checkpoint achieving the best validation performance is retained as the final model.

\subsection{Network Architecture}
\label{subsec:network_arch}
In principle, any ECG classification architecture, including both CNN-based and Transformer-based architectures, can be incorporated into the proposed framework. However, state-of-the-art Transformer-based ECG models typically rely on computationally expensive self-supervised pretraining to achieve competitive performance \citep{zhou2025enhancing}. Therefore, for proof of concept, we instantiate the proposed framework using a CNN-based backbone. Specifically, we use xresnet1d50 \citep{mehari2023towards}, a one-dimensional adaptation of the xresnet architecture \citep{he2019bag}, as the backbone network $\mathbf{b}(\mathbf{X}; \theta_l)$.

To estimate the expert weights, we employ a lightweight gating function $\mathbf{g}(\mathbf{X}_t;\gamma)$, parameterized by $\gamma$. Specifically, the input signal is first compressed into a global feature vector via adaptive average pooling over the temporal dimension, followed by a flattening operation. The resulting feature representation is then passed through a two-layer multilayer perceptron (MLP) with a ReLU activation and a hidden dimension of 128, where a dropout layer with a rate of 0.1 is inserted between the two fully connected layers for regularization. The gating network outputs an $L$-dimensional score vector, whose elements correspond to the scores assigned to individual experts. The output scores are then normalized using a softmax function. For the dense variant, we use these normalized scores as the expert weights $\mathbf g(\mathbf X_t; \gamma)$, while for the sparse variant, we preserve the expert with the highest normalized score.

\section{Experiments}
\subsection{Datasets}
We evaluate our method on PTB-XL \citep{wagner2020ptb}, a widely adopted benchmark for automated ECG interpretation, and EchoNext \citep{poterucha2025detecting}, a recently introduced benchmark for ECG-based structural heart disease detection. We use PTB-XL v1.0.3 \citep{PhysioNet-ptb-xl-1.0.3} and EchoNext v1.1.0 \citep{PhysioNet-echonext-1.1.0} throughout the experiments.

PTB-XL contains 21,799 clinical 12-lead ECG recordings with a duration of 10 seconds, collected from 18,869 adult patients, including 52\% male and 48\% female subjects. Following the SCP-ECG standard, each ECG record is annotated with 71 diagnostic statements, covering 44 diagnostic, 19 form, and 12 rhythm statements. The diagnostic statements are further organized into 23 subclasses and 5 superclasses, forming a hierarchical label structure \citep{strodthoff2020deep}. Following the stratified splitting strategy, PTB-XL provides predefined training, validation, and test sets with an approximate ratio of 8:1:1 while preserving patient-level separation  \citep{PhysioNet-ptb-xl-1.0.3}. Based on this hierarchical annotation scheme, six multi-label classification tasks are considered in this study, including PTB-XL-all, PTB-XL-diag, PTB-XL-form, PTB-XL-rhythm, PTB-XL-sub, and PTB-XL-super.

EchoNext contains 100,000 12-lead ECG recordings with a duration of 10 seconds, collected from 36,286 adult patients. Each ECG is annotated with 11 binary labels indicating the presence or absence of conditions identified from the corresponding clinical echocardiography reports according to established echocardiographic guidelines. The dataset adopts patient-level splitting for training, validation, and testing, where only one ECG per patient is retained in the validation and test sets. The final training, validation, and test sets contain 72,475, 4,626, and 5,442 ECG recordings, respectively \citep{poterucha2025detecting}. The test set includes subjects from diverse clinical contexts, including emergency, inpatient, outpatient, procedural, and unknown settings, with 50.2\% female and 49.8\% male subjects. Following \cite{al-masud2026benchmarking}, we formulate the EchoNext task as a 11-condition multi-label classification problem.

\subsection{Implementation Setting}
\label{subsec:imple_set}
As mentioned before, the default architecture of each expert $\mathbf{b}(\mathbf{X};\theta)$ is xresnet1d50. For the single expert learning stage, model parameters are optimized using AdamW with an initial learning rate of 0.01 and a weight decay of 0.05. The head dropout rate is set to 0.1. We train the model for 50 epochs with a batch size of 64 and adopt the OneCycleLR scheduler 
and cosine annealing strategy.
For input cropping, we use a default crop duration of 2.5 seconds, corresponding to $Q'=1250$ for PTB-XL with a sampling rate of 500 Hz and $Q'=625$ for EchoNext with a sampling rate of 250 Hz. We denote the model trained with this training recipe as EL-ECG. The baseline model is trained with a batch size of 128, a weight decay of 0.01, and a head dropout rate of 0.5, which is presented as the default setting in  \citep{strodthoff2020deep}. 

For the expert aggregation stage, we use a lower learning rate of 0.0001, a weight decay of 0.0005, and train for 10 epochs. The dense aggregation model consists of 10 experts and utilizes all experts for prediction. In contrast, the sparse aggregation model reduces the number of experts to 2 with  one active expert for lightweight inference. The load balancing loss weight is set to $\lambda=0.01$. We use macro-AUROC as the primary evaluation metric, following previous studies \citep{wagner2020ptb, al-masud2026benchmarking}. At both stages, models are evaluated on the validation set after each epoch, and the checkpoint achieving the highest macro-AUROC is selected as the final model, as described in Section \ref{subsec:el_agg}. The dense and sparse aggregation models are denoted as ELA-ECG-all and ELA-ECG-light, respectively.

\subsection{Comparison with State-of-the-Art Methods}
\label{subsec:comparison_in_bench}
Reliable benchmarks with standardized data splits are essential for fair evaluation and progress tracking in ECG classification. Both PTB-XL and EchoNext provide official patient-wise training, validation, and test splits, enabling direct comparison among different approaches while minimizing the influence of data partition variations. We compare our proposed methods (EL-ECG, ELA-ECG-light, and ELA-ECG-all) with representative alternatives under the same evaluation protocols. These alternatives cover different architectural paradigms, including Transformer-based models (ECG-JEPA \citep{kim2024learning}, ST-MEM \citep{na2024guiding}, HuBERT-ECG \citep{coppola2024hubert}, and ECG-FM \citep{mckeen2025ecg}), CNN-based models (MERL \citep{liu2024zero}, ECGFM-KED \citep{tian2024foundation}, ECGFounder \citep{li2025electrocardiogram}, Net1D \citep{li2025electrocardiogram} and the standard xresnet1d50 trained using the baseline recipe described in Section \ref{subsec:imple_set}), and state-space models (ECG-CPC \citep{al-masud2026benchmarking} and S4 \citep{mehari2023towards}). 

Table \ref{tab:main_results} presents the performance on the PTB-XL-all and EchoNext benchmarks, together with the training paradigms of different methods. First, the proposed training recipe (EL-ECG) significantly improves the performance of the baseline single-expert model (xresnet1d50), achieving 94.2\% (0.37) compared with 92.8\% (0.22) on PTB-XL-all and 82.1\% (0.38) compared with 81.6\% (0.34) on EchoNext. The sparse aggregation method (ELA-ECG-light) further enhances the performance, reaching 94.5\% (0.13) and 82.3\% (0.32), respectively, while maintaining the same number of active parameters and only doubling the total parameters compared with the single-expert model. The dense aggregation mechanism achieves additional performance gains, obtaining the best results of 95.0\% (0.06) and 83.2\% (0.06), respectively, by leveraging all experts with ten times more active parameters. 

When compared with other methods, including those leveraging 174000--10.7 million pre-training samples and containing 1.0--97.2 million parameters, the proposed ELA-ECG-all achieves the highest performance on the two representative multi-label tasks, despite using no external pre-training data and containing only 9.6 million  parameters. This result indicates that the proposed expert aggregation strategy can effectively improve ECG representation learning without relying on large-scale pre-training. Furthermore, with the proposed training recipe, the single-expert model EL-ECG achieves comparable performance to the strong baseline S4, demonstrating the effectiveness of the proposed expert learning strategy even without expert aggregation.

Beyond the two main benchmarks, the proposed methods consistently maintain advantages on other PTB-XL classification tasks, including PTB-XL-diag, PTB-XL-form, PTB-XL-rhythm, PTB-XL-sub, and PTB-XL-super, as reported in Table \ref{tab:ptbxl_comparison} of the Appendix. 

To provide a comprehensive comparison across different tasks, we further summarize the ranking results of all methods based on macro-AUROC values on the corresponding test sets. 
ELA-ECG-all achieves the first rank on 6 out of 7 multi-label tasks among 14 compared ECG classification methods. Meanwhile, ELA-ECG-light consistently achieves top-three rankings on 6 out of 7 tasks, indicating that the proposed framework remains effective even with a lightweight aggregation strategy. EL-ECG also remains competitive and substantially improves upon the baseline xresnet1d50, further validating the effectiveness of the proposed training recipe.

Notably, these comparisons are not limited to a single methodological paradigm but cover several representative directions in recent ECG analysis, including self-supervised learning, supervised pre-training, and advanced neural architecture design. The consistent improvements across diverse benchmarks demonstrate the strong generalization capability of the proposed framework and its competitive performance among current ECG classification approaches.

\begin{table*}[!t]
	\footnotesize
	\centering
	\renewcommand{\arraystretch}{1.1}
	\caption{
		Performance comparison of different ECG models on the PTB-XL and EchoNext benchmarks.
		PT: pretraining strategy (SSL, self-supervised learning; WS, weakly supervised learning; SL, supervised learning).
		PT Data: number of ECG recordings used for pretraining.
		Params: activated/total parameters for sparse models and total parameters for dense models. k and M denote thousand and million, respectively, for both PT Data and Params.
		Results of the proposed methods (EL-ECG, ELA-ECG-light, and ELA-ECG-all) and xresnet1d50 are reported as mean macro-AUROC (standard deviation) across ten random seeds. Results of other competing methods are adopted from \cite{al-masud2026benchmarking}. Best results are highlighted in bold.
	}
	\label{tab:main_results}
	
	\begin{tabular}{lcccccc}
		\toprule
		\multirow{2}{*}{Method} &
		\multirow{2}{*}{Backbone} &
		\multirow{2}{*}{PT} &
		\multirow{2}{*}{PT Data} &
		\multirow{2}{*}{Params} &
		\multicolumn{2}{c}{Macro AUROC (\%)} \\
		\cmidrule(lr){6-7}
		& & & & & PTB-XL-all & EchoNext \\
		\midrule
		
		ECG-JEPA      & Transformer & SSL & 174k  & 87.2M & 94.0 & 81.7 \\
		ST-MEM        & Transformer & SSL & 174k  & 90.3M & 90.8 & 81.6 \\
		HuBERT-ECG    & Transformer & SSL & 9.1M  & 97.2M & 91.5 & 79.2 \\
		ECG-FM        & Transformer & SSL & 1.5M  & 93.9M & 92.7 & 77.2 \\
		MERL          & CNN         & WS  & 800k  & 4.6M  & 92.5 & 82.2 \\
		ECGFM-KED     & CNN         & WS  & 800k  & 9.7M  & 88.9 & 80.6 \\
		ECGFounder    & CNN         & SL  & 10.7M & 33.8M & 93.4 & 81.7 \\
		ECG-CPC       & SSM         & SSL & 10.7M & 3.8M  & 94.9 & 83.1 \\
		Net1D         & CNN         & --  & --    & 33.8M & 92.9 & 80.3 \\
		S4            & SSM         & --  & --    & 2.2M  & 94.1 & 81.9 \\
		xresnet1d50 & CNN      & --  & --    & 1.0M  & 92.8 (0.22) &  81.6 (0.34)  \\
		\midrule
		EL-ECG     & CNN         & --  & --    & 1.0M  & 94.2 (0.37) & 82.1 (0.38) \\
		ELA-ECG-light   & CNN         & --  & --    & 1.0M/1.9M  & 94.5 (0.13) & 82.3 (0.32) \\
		ELA-ECG-all & CNN         & --  & --    & 9.6M  & \textbf{95.0} (0.06) & \textbf{83.2} (0.06) \\
		\bottomrule
		
	\end{tabular}
\end{table*}

%

\subsection{Effect of the Number of Experts}
\begin{figure*}[!t]
	\centering
	
	\subfloat[\label{fig:ptb_dense}]{
		\includegraphics[width=0.48\linewidth]
		{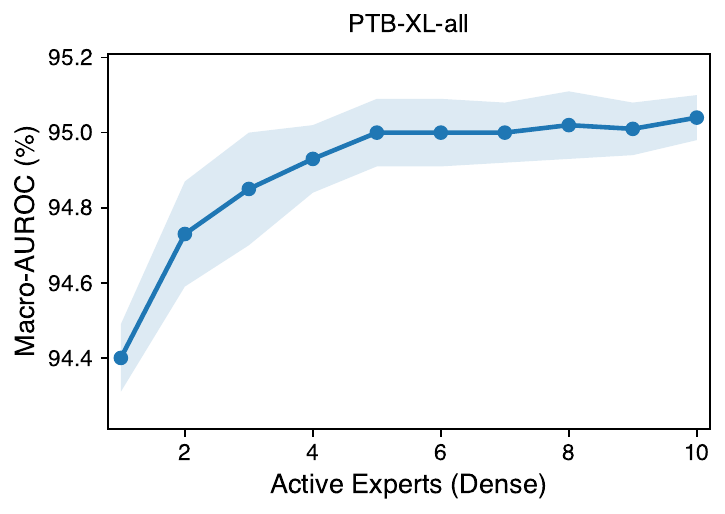}
	}
	\subfloat[\label{fig:echo_dense}]{
		\includegraphics[width=0.48\linewidth]
		{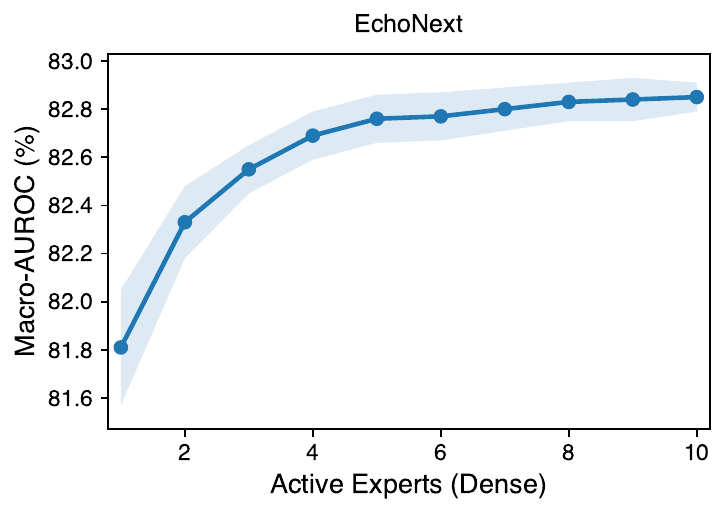}
	}

	\subfloat[\label{fig:ptb_sparse}]{
		\includegraphics[width=0.48\linewidth]
		{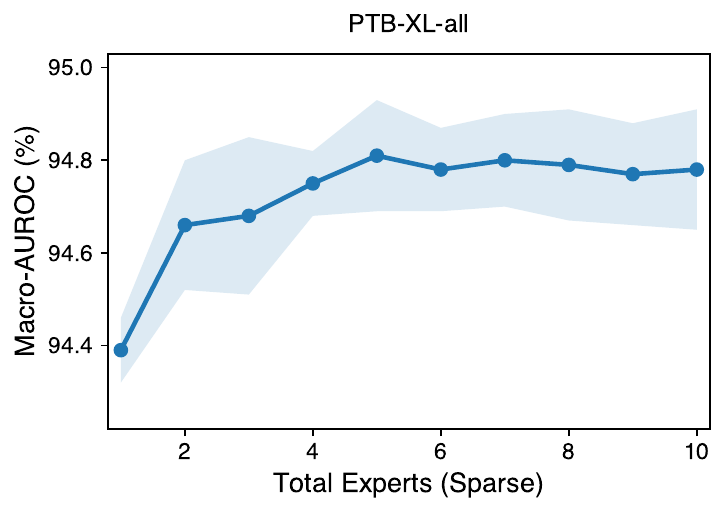}
	}
	\subfloat[\label{fig:echo_sparse}]{
		\includegraphics[width=0.48\linewidth]
		{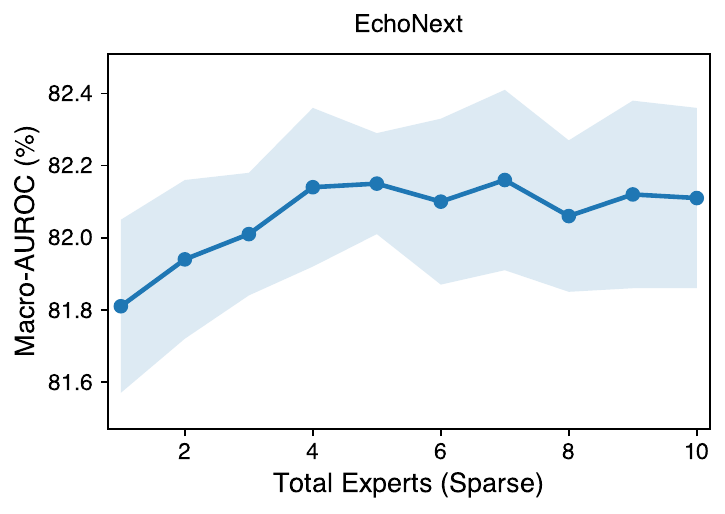}
	}
	
	\caption{
		Validation Macro-AUROC under different numbers of aggregated experts on PTB-XL-all and EchoNext datasets. The solid lines represent the mean values, while the shaded regions indicate the corresponding standard deviations across 10 runs.
	}
	\label{fig:expert_number_ablation}
\end{figure*}

In this section, we investigate the effect of the number of experts on model performance. For the dense aggregation model, we vary the number of active experts. For the sparse aggregation model, we vary the total number of experts while keeping only one expert active. The validation performance of both variants is presented in Figure \ref{fig:expert_number_ablation}. For the dense model, the validation performance consistently improves as the number of experts increases and gradually saturates on both the PTB-XL-all and EchoNext datasets. In contrast, the sparse model exhibits a similar but less pronounced trend. The dense model also consistently exhibits relatively small standard deviations across different numbers of experts, and the standard deviations remain low as the number of experts increases, indicating stable performance across different expert configurations. In contrast, although the mean performance of the sparse model also improves with more experts, its standard deviations remain substantially larger, leading to considerable overlap between the shaded performance ranges of the 2-expert and 10-expert models.

To gain further insights into the behavior of the final dense aggregation model with ten experts, we analyze the effective rank of the expert prediction matrix across ten independently trained models on the validation set. The effective rank is defined as the minimum number of singular values required to explain 99\% of the prediction energy. Across the ten runs, the average effective rank is 2.03 (0.07). On average, 50.4\% (2.46) of the validation samples have an effective rank of one. Although the proportion of samples gradually decreases as the effective rank increases, effective ranks of up to eight are observed across the ten runs. These observations suggest that, although the predictions of different experts are often highly correlated for many samples, more diverse prediction patterns may still exist for a substantial proportion of samples.

\subsection{Ablation Study}
\label{subsec:ablation_study}
\begin{figure*}[!t]
	\centering
	
	\subfloat[\label{fig:batch_size}]{
		\includegraphics[width=0.48\linewidth]
		{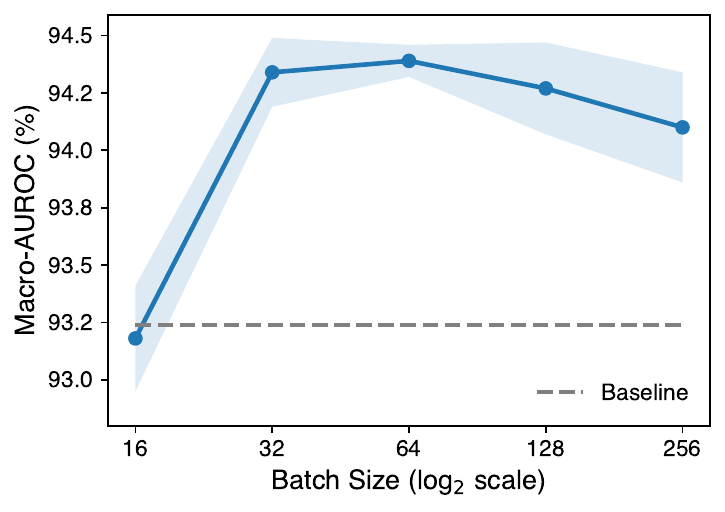}
	}
	\subfloat[\label{fig:weight_decay}]{
		\includegraphics[width=0.48\linewidth]
		{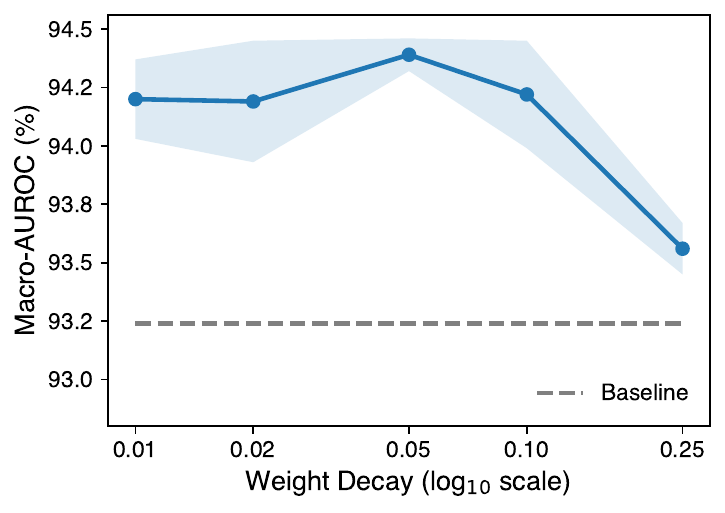}
	}
	
	\subfloat[\label{fig:head_dropout}]{
		\includegraphics[width=0.48\linewidth]
		{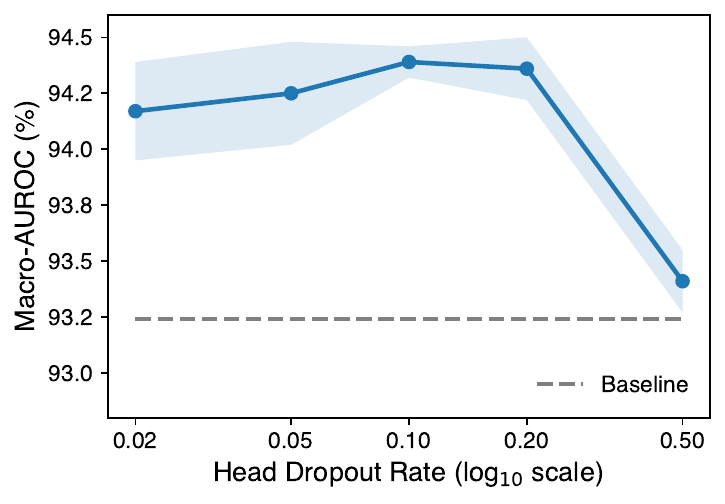}
	}
	\subfloat[\label{fig:crop_size}]{
		\includegraphics[width=0.48\linewidth]
		{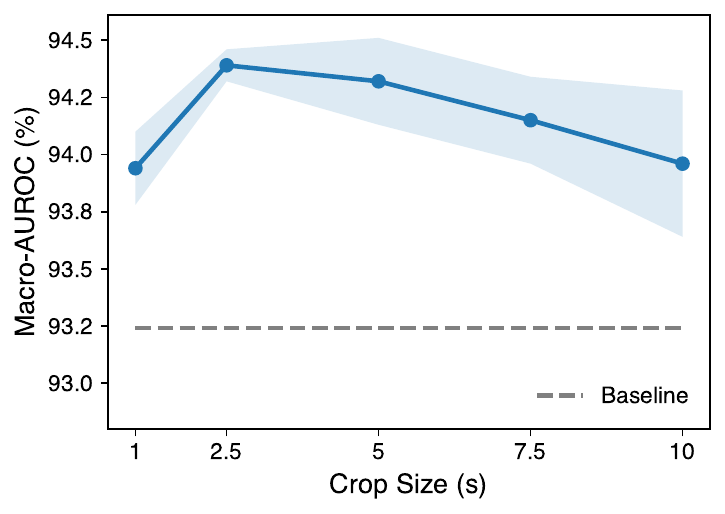}
	}
	
	\caption{
		Validation Macro-AUROC under different hyperparameter settings on the PTB-XL-all dataset. Solid lines represent the mean performance, while the shaded regions indicate one standard deviation across 10 runs. The dashed gray line corresponds to the baseline training recipe described in Section \ref{subsec:imple_set}.
	}
	\label{fig:hyperparameter_ablation}
\end{figure*}

We conduct an ablation study to investigate the influence of four key training hyperparameters, including the batch size, weight decay, head dropout rate, and crop size, on the proposed single-expert training recipe. All remaining hyperparameters are fixed to the default configuration described in Section \ref{subsec:imple_set}. Figure~\ref{fig:hyperparameter_ablation} presents the validation performance on PTB-XL-all, where the dashed gray line indicates the performance of the baseline training recipe reported in \cite{strodthoff2020deep}. Overall, the results show that model performance is affected by all four hyperparameters, although to different extents. Among the evaluated settings, the default configuration, including a batch size of 64, a weight decay of 0.05, a head dropout rate of 0.1, and a crop size of 2.5 seconds, achieves the best validation performance. When the standard deviations are taken into account, nearby hyperparameter values exhibit comparable performance, indicating that configurations around the default setting achieve similar performance. We further evaluate these nearby configurations on the test set and find that they also achieve comparable performance. In contrast, configurations farther away from the default setting, such as using a head dropout rate of 0.5, lead to a clear degradation in performance. A similar trend has also been observed for Transformer-based ECG models \citep{zhou2025enhancing}, highlighting the importance of carefully selecting regularization-related hyperparameters across different ECG model architectures.

\subsection{Generalization Across Different Backbones}
\label{subsec:backbones}

\begin{figure*}[!t]
	\centering
	
	\subfloat[\label{fig:backbone_comparison}]{
		\includegraphics[width=0.96\linewidth]
		{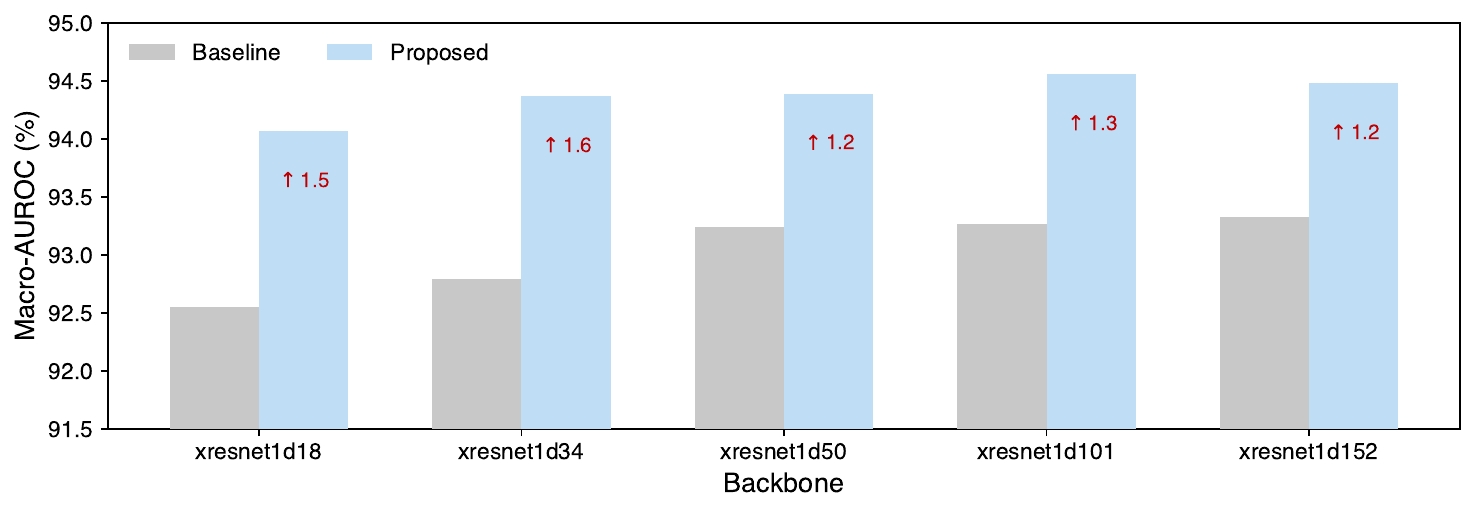}
	}
	
	\subfloat[\label{fig:backbone_scaling_dense}]{
		\includegraphics[width=0.48\linewidth]
		{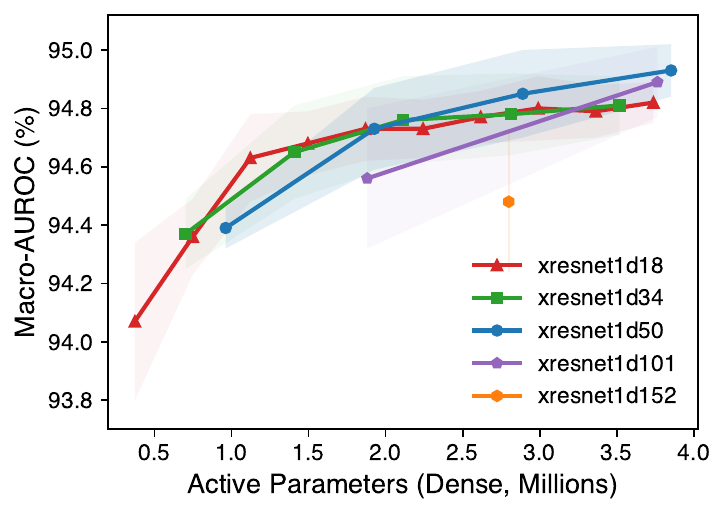}
	}
	\subfloat[\label{fig:backbone_scaling_sparse}]{
		\includegraphics[width=0.48\linewidth]
		{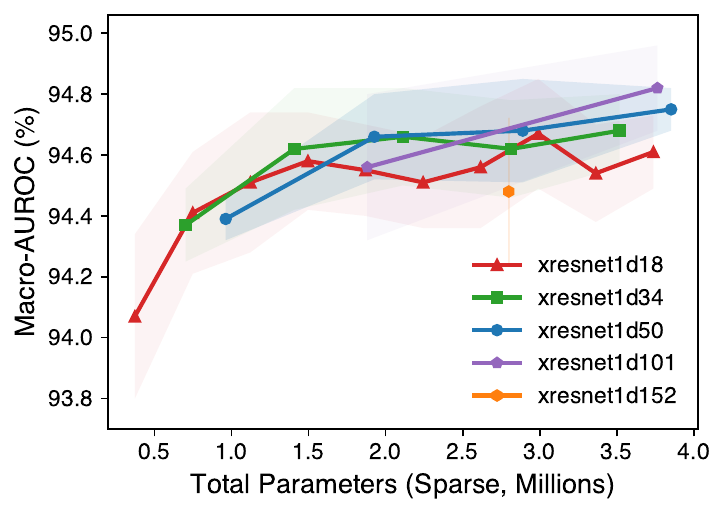}
	}
	
	\caption{
		Validation Macro-AUROC on the PTB-XL-all dataset under different backbone architectures and model scaling strategies.
		(a) Performance comparison between the baseline and the proposed training recipe across five xresnet backbones.
		(b) Dense scaling by increasing the number of active parameters through introducing more experts with full activation.
		(c) Sparse scaling by increasing the total number of experts while keeping the number of active experts fixed at one.
	}
	\label{fig:backbone_scaling}
\end{figure*}

In this section, we investigate whether the proposed expert learning and expert aggregation strategies generalize to different CNN backbones, including xresnet1d18, xresnet1d34, xresnet1d101, and xresnet1d152. Fig.~\ref{fig:backbone_scaling}(a) shows that the proposed expert learning strategy consistently improves the validation macro-AUROC on PTB-XL-all by 1.2--1.6 percentage points across all evaluated backbones, demonstrating that the proposed training recipe is not specific to a particular network architecture.

Fig. \ref{fig:backbone_scaling}(b) and (c) further evaluate the dense and sparse expert aggregation strategies on different backbones. To facilitate a fair comparison, the total number of parameters is restricted to fewer than 4.0 million. Since the single-expert xresnet1d152 already contains approximately 2.8 million parameters, only its single-expert performance is shown in the figures for reference. For the remaining backbones, the parameter budget is increased by introducing additional homogeneous experts. As shown in Figures \ref{fig:backbone_scaling_dense} and \ref{fig:backbone_scaling_sparse}, both dense and sparse aggregation exhibit trends similar to those observed for xresnet1d50, where the performance generally improves as more experts are introduced. Additional experiments on xresnet1d152 also show a similar trend beyond the parameter range presented in the figures. Overall, these results indicate that the proposed expert learning and expert aggregation strategies generalize well across different CNN backbones, rather than being limited to a specific architecture.

\section{Discussion}
In this study, we introduced ELA-ECG, a two-stage Expert Learning and Aggregation framework that improves ECG classification through enhanced expert training and collaborative prediction among multiple experts. 
Evaluated on the PTB-XL and EchoNext benchmarks, ELA-ECG-all, with 9.6 million active parameters, achieves the best performance in 6 out of 7 multi-label classification tasks among 14 recent methods, while ELA-ECG-light achieves top-three performance with only 1 million active parameters. 
The model scale of ELA-ECG remains competitive in terms of parameter efficiency compared with existing approaches employing models ranging from 1.0 million to 97.2 million parameters. 
Notably, the performance gains of the proposed method are achieved without relying on large-scale pretraining datasets, whereas several comparison methods leverage pretraining datasets ranging from 174000 to 10.7 million ECG recordings. 
This contrast highlights a key implication of our work: decomposing ECG representation learning into specialized experts and aggregating their predictions provides a scalable and data-efficient alternative to simply increasing model capacity or expanding pretraining data. 
The remainder of this discussion provides further insights into the proposed method.

\subsection{Revisiting the Importance of Training Recipes}
The results of this study highlight that training strategies remain a critical yet often underestimated factor in ECG classification. 
Recent efforts to improve ECG classification performance have primarily focused on designing novel architectures \citep{mehari2023towards} and leveraging large-scale pretraining datasets \citep{al-masud2026benchmarking, mckeen2025ecg}. 
In contrast, our results suggest that substantial performance gains can also be achieved through carefully designed training recipes. 
The effectiveness of the proposed training recipe is consistently demonstrated across five CNN backbones evaluated in this study. 
Similarly, recent studies have shown that training recipes are also important for Transformer-based backbones \citep{zhou2025enhancing, zhou2025bridging}. 
These observations indicate that optimization and regularization strategies deserve attention comparable to that given to model architectures when developing high-performance ECG classification systems.

One possible explanation for these observations comes from statistical learning theory \citep{maleki2026high}. Although modern deep neural networks are sufficiently expressive to perfectly fit the training data, good generalization depends not only on data fitting but also on the effective complexity of the learned solution. In this context, the explicit and implicit regularization introduced by the proposed training recipe may help control the effective complexity of the learned solution. Consistent with previous studies on ECG modeling \citep{zhou2025enhancing,zhou2025bridging}, models without sufficient regularization in our study readily interpolated the training data and achieved near-zero training error. Interestingly, however, the best-performing models did not correspond to those with the smallest training error, but instead typically maintained a relatively small gap between training and validation errors. These observations suggest that the regularization introduced by the proposed training recipe may contribute to improved generalization by favoring solutions with lower effective complexity, providing one possible explanation for its effectiveness.

\subsection{Understanding Expert Aggregation}
Another important finding is that independently trained experts remain beneficial even when they share the same network architecture. 
Since each expert is optimized from a different random initialization, stochastic optimization in a non-convex landscape, together with regularization, can lead to distinct solutions. 
Although each expert individually achieves strong performance, our results show that aggregating multiple experts can further improve classification performance. 
This benefit is also consistently observed across five CNN backbones. 
This finding may provide a useful direction for improving ECG models beyond architectural modifications.

We performed effective-rank analysis to provide an empirical perspective on this phenomenon. 
Although approximately half of the validation samples exhibit a dominant prediction pattern that can be captured by a single principal component, the remaining samples require multiple components to explain the majority of prediction energy. 
This observation suggests that different experts may capture complementary characteristics for a substantial proportion of samples, providing one possible explanation for the consistent performance improvements achieved through expert aggregation. 
At the same time, the predominantly low effective ranks are also consistent with the gradually diminishing performance gains observed when increasing the number of experts.

\subsection{Practical Implications}
From a practical perspective, the proposed framework provides both dense and sparse aggregation strategies, enabling a flexible trade-off between predictive performance and computational cost. 
The dense aggregation model achieves the best predictive performance by combining all available experts, making it suitable for computation-rich environments such as cloud-based platforms or centralized hospital computing infrastructures. 
In contrast, the sparse aggregation model activates only a single expert during inference while maintaining competitive performance, making it attractive for resource-constrained scenarios. 
This flexibility may facilitate deployment across diverse healthcare settings with varying computational resources.

\subsection{Limitations and Future Directions}

Several limitations should also be acknowledged. 
First, this work focuses on homogeneous experts constructed from the same backbone architecture, while heterogeneous combinations of expert architectures may introduce additional diversity and deserve further investigation. 
Second, although the aggregation framework is validated on multiple CNN backbones, extending it to Transformer-based models remains an important avenue for future research. 
Third, this work focuses on ECG classification, and extending the framework to regression tasks represents another potential direction to broaden its applicability. 
Finally, the effective-rank analysis presented in this work is primarily empirical. A more rigorous theoretical understanding of why independently optimized experts exhibit complementary prediction behaviors would further strengthen the mechanistic interpretation of the proposed framework.

\section{Conclusion}
In this study, we proposed ELA-ECG, a two-stage Expert Learning and Aggregation framework that improves ECG classification through specialized expert learning and collaborative prediction. 
Experiments on the PTB-XL and EchoNext benchmarks demonstrated that supervised ECG models can achieve strong performance without relying on large-scale pretraining datasets. 
These findings highlight the importance of training strategies and expert collaboration as promising directions for developing scalable and data-efficient ECG artificial intelligence systems.

\newpage
\appendix
\renewcommand{\thetable}{A.\arabic{table}}
\renewcommand{\thefigure}{A.\arabic{figure}}
\setcounter{table}{0}
\setcounter{figure}{0}

Table \ref{tab:ptbxl_comparison} presents the performance comparison of different methods on the other PTB-XL classification tasks, including PTB-XL-diag, PTB-XL-form, PTB-XL-rhythm, PTB-XL-sub, and PTB-XL-super. The proposed approach maintains competitive performance across these tasks.

\begin{table*}
	\centering
	\captionof{table}{
		Performance comparison of different ECG models on the PTB-XL benchmarks.
		Results of the proposed methods (EL-ECG, ELA-ECG-light, and ELA-ECG-all) and xresnet1d50 are reported as mean macro-AUROC (standard deviation) across ten random seeds. Results of the other competing methods are taken from \cite{al-masud2026benchmarking}. Following \cite{al-masud2026benchmarking}, the results on PTB-XL-diag, PTB-XL-form, and PTB-XL-rhythm are obtained by evaluating models trained on PTB-XL-all. The best result for each task is highlighted in bold.
	}
	
	\label{tab:ptbxl_comparison}
	\footnotesize
	\renewcommand{\arraystretch}{1.1}
	\begin{tabular}{lccccc}
		
		\toprule
		
		\multirow{2}{*}{Method} & \multicolumn{5}{c}{Macro-AUROC (\%)} \\
		\cmidrule(lr){2-6}
		& PTB-XL-diag & PTB-XL-form & PTB-XL-rhythm & PTB-XL-sub & PTB-XL-super \\

		\midrule
		ECG-JEPA      & 94.6 & 91.2 & 95.6 & 93.5 & 92.1 \\
		ST-MEM        & 90.4 & 88.7 & 95.1 & 91.6 & 90.1 \\
		HuBERT-ECG    & 92.5 & 86.0 & 95.0 & 91.8 & 90.8 \\
		ECG-FM        & 92.6 & 90.4 & 95.9 & 93.2 & 91.6 \\
		MERL          & 94.2 & 89.1 & 91.2 & 93.7 & 93.0 \\
		ECGFM-KED     & 91.3 & 82.9 & 88.8 & 90.8 & 90.5 \\
		ECGFounder    & 95.0 & 87.5 & 96.5 & 94.3 & 93.5 \\
		ECG-CPC       & 95.1 & \textbf{93.4} & 95.9 & 94.0 & 93.4 \\
		Net1D         & 94.0 & 89.3 & 93.7 & 92.6 & 92.4 \\
		S4            & 94.3 & 91.9 & 95.6 & 93.8 & 93.2 \\
		xresnet1d50   & 94.0 (0.12) & 85.3 (0.47) & 95.3 (0.14) & 93.2 (0.48) & 93.4 (0.08) \\
		\midrule
		EL-ECG        & 94.6 (0.26) & 89.2 (0.59) & 96.3 (0.17) & 94.0 (0.20) & 93.7 (0.05) \\
		ELA-ECG-light & 95.0 (0.15) & 89.6 (0.62) & 96.4 (0.08) & 94.3 (0.20) & 93.8 (0.09) \\
		ELA-ECG-all   & \textbf{95.5} (0.04) & 90.4 (0.25) & \textbf{96.8} (0.03) & \textbf{94.6} (0.09) & \textbf{94.0} (0.04) \\
		\bottomrule
	\end{tabular}
\end{table*}

\bibliographystyle{rss} 
\bibliography{reference}

\begin{thebibliography}{44}
\expandafter\ifx\csname natexlab\endcsname\relax\def\natexlab#1{#1}\fi
\expandafter\ifx\csname url\endcsname\relax
  \def\url#1{\texttt{#1}}\fi
\expandafter\ifx\csname urlprefix\endcsname\relax\def\urlprefix{URL: }\fi

\bibitem[{Al-Masud et~al.(2026)Al-Masud, Alcaraz and
  Strodthoff}]{al-masud2026benchmarking}
Al-Masud, M.~A., Alcaraz, J.~L. and Strodthoff, N. (2026) Benchmarking {ECG}
  {FM}s: A reality check across clinical tasks.
\newblock In \textit{The Fourteenth International Conference on Learning
  Representations}.
\newblock \urlprefix\url{https://openreview.net/forum?id=xXRqWpt3Xr}.

\bibitem[{Bao et~al.(2021)Bao, Dong, Piao and Wei}]{bao2021beit}
Bao, H., Dong, L., Piao, S. and Wei, F. (2021) Beit: Bert pre-training of image
  transformers.
\newblock \textit{arXiv:2106.08254}.

\bibitem[{Coppola et~al.(2024)Coppola, Savardi, Massussi, Adamo, Metra and
  Signoroni}]{coppola2024hubert}
Coppola, E., Savardi, M., Massussi, M., Adamo, M., Metra, M. and Signoroni, A.
  (2024) Hubert-ecg: a self-supervised foundation model for broad and scalable
  cardiac applications.
\newblock \textit{medRxiv}, 2024--11.

\bibitem[{Devlin et~al.(2019)Devlin, Chang, Lee and Toutanova}]{devlin2019bert}
Devlin, J., Chang, M.-W., Lee, K. and Toutanova, K. (2019) Bert: Pre-training
  of deep bidirectional transformers for language understanding.
\newblock \textit{arXiv:1810.04805}.

\bibitem[{Diao et~al.(2025)Diao, Xu, Cheng, Zhou, Liu, Huo, Lu, Huang, He, Liu
  et~al.}]{diao2025speed}
Diao, X., Xu, W., Cheng, H., Zhou, Y., Liu, Y., Huo, Y., Lu, J., Huang, J., He,
  J., Liu, F. et~al. (2025) Speed-tr: a self-distilled and pre-trained
  transformer model for enhanced ecg detection of tricuspid regurgitation.
\newblock \textit{npj Digital Medicine}, \textbf{8}, 650.

\bibitem[{Elias and Finer(2025{\natexlab{a}})}]{elias2025echonext}
Elias, P. and Finer, J. (2025{\natexlab{a}}) Echonext: A dataset for detecting
  echocardiogram-confirmed structural heart disease from ecgs.

\bibitem[{Elias and Finer(2025{\natexlab{b}})}]{PhysioNet-echonext-1.1.0}
--- (2025{\natexlab{b}}) {EchoNext: A Dataset for Detecting
  Echocardiogram-Confirmed Structural Heart Disease from ECGs}.
\newblock \textit{{PhysioNet}}.
\newblock \urlprefix\url{https://doi.org/10.13026/3ykd-bf14}.
\newblock Version 1.1.0.

\bibitem[{Fedus et~al.(2022)Fedus, Zoph and Shazeer}]{fedus2022switch}
Fedus, W., Zoph, B. and Shazeer, N. (2022) Switch transformers: Scaling to
  trillion parameter models with simple and efficient sparsity.
\newblock \textit{Journal of Machine Learning Research}, \textbf{23}, 1--39.

\bibitem[{Gow et~al.(2023)Gow, Pollard, Nathanson, Johnson, Moody, Fernandes,
  Greenbaum, Waks, Eslami, Carbonati, Chaudhari, Herbst, Moukheiber, Berkowitz,
  Mark and Horng}]{PhysioNet-mimic-iv-ecg-1.0}
Gow, B., Pollard, T., Nathanson, L.~A., Johnson, A., Moody, B., Fernandes, C.,
  Greenbaum, N., Waks, J.~W., Eslami, P., Carbonati, T., Chaudhari, A., Herbst,
  E., Moukheiber, D., Berkowitz, S., Mark, R. and Horng, S. (2023)
  {MIMIC-IV-ECG: Diagnostic Electrocardiogram Matched Subset}.
\newblock \textit{{PhysioNet}}.
\newblock \urlprefix\url{https://doi.org/10.13026/4nqg-sb35}.
\newblock Version 1.0.

\bibitem[{Hannun et~al.(2019)Hannun, Rajpurkar, Haghpanahi, Tison, Bourn,
  Turakhia and Ng}]{hannun2019cardiologist}
Hannun, A.~Y., Rajpurkar, P., Haghpanahi, M., Tison, G.~H., Bourn, C.,
  Turakhia, M.~P. and Ng, A.~Y. (2019) Cardiologist-level arrhythmia detection
  and classification in ambulatory electrocardiograms using a deep neural
  network.
\newblock \textit{Nature medicine}, \textbf{25}, 65--69.

\bibitem[{He et~al.(2022)He, Chen, Xie, Li, Doll{\'a}r and
  Girshick}]{he2021masked}
He, K., Chen, X., Xie, S., Li, Y., Doll{\'a}r, P. and Girshick, R. (2022)
  Masked autoencoders are scalable vision learners.
\newblock In \textit{Proc. IEEE/CVF Conf. Comput. Vis. Pattern Recognit.,
  \textnormal{2022, pp. 16000--16009}}.

\bibitem[{He et~al.(2019)He, Zhang, Zhang, Zhang, Xie and Li}]{he2019bag}
He, T., Zhang, Z., Zhang, H., Zhang, Z., Xie, J. and Li, M. (2019) Bag of
  tricks for image classification with convolutional neural networks.
\newblock In \textit{Proceedings of the IEEE/CVF conference on computer vision
  and pattern recognition}, 558--567.

\bibitem[{Hoffmann et~al.(2022)Hoffmann, Borgeaud, Mensch, Buchatskaya, Cai,
  Rutherford, Casas, Hendricks, Welbl, Clark et~al.}]{hoffmann2022training}
Hoffmann, J., Borgeaud, S., Mensch, A., Buchatskaya, E., Cai, T., Rutherford,
  E., Casas, D. d.~L., Hendricks, L.~A., Welbl, J., Clark, A. et~al. (2022)
  Training compute-optimal large language models.
\newblock \textit{arXiv preprint arXiv:2203.15556}.

\bibitem[{Hong et~al.(2020)Hong, Xu, Khare, Priambada, Maher, Aljiffry, Sun and
  Tumanov}]{hong2020holmes}
Hong, S., Xu, Y., Khare, A., Priambada, S., Maher, K., Aljiffry, A., Sun, J.
  and Tumanov, A. (2020) Holmes: health online model ensemble serving for deep
  learning models in intensive care units.
\newblock In \textit{Proceedings of the 26th ACM SIGKDD International
  Conference on Knowledge Discovery \& Data Mining}, 1614--1624.

\bibitem[{Jacobs et~al.(1991)Jacobs, Jordan, Nowlan and
  Hinton}]{jacobs1991adaptive}
Jacobs, R.~A., Jordan, M.~I., Nowlan, S.~J. and Hinton, G.~E. (1991) Adaptive
  mixtures of local experts.
\newblock \textit{Neural Computation}, \textbf{3}, 79--87.

\bibitem[{Joglar et~al.(2024)Joglar, Chung, Armbruster, Benjamin, Chyou,
  Cronin, Deswal, Eckhardt, Goldberger, Gopinathannair et~al.}]{joglar20242023}
Joglar, J.~A., Chung, M.~K., Armbruster, A.~L., Benjamin, E.~J., Chyou, J.~Y.,
  Cronin, E.~M., Deswal, A., Eckhardt, L.~L., Goldberger, Z.~D.,
  Gopinathannair, R. et~al. (2024) 2023 acc/aha/accp/hrs guideline for the
  diagnosis and management of atrial fibrillation: a report of the american
  college of cardiology/american heart association joint committee on clinical
  practice guidelines.
\newblock \textit{Circulation}, \textbf{149}, e1--e156.

\bibitem[{Jordan and Jacobs(1994)}]{jordan1994hierarchical}
Jordan, M.~I. and Jacobs, R.~A. (1994) Hierarchical mixtures of experts and the
  em algorithm.
\newblock \textit{Neural computation}, \textbf{6}, 181--214.

\bibitem[{Kaplan et~al.(2020)Kaplan, McCandlish, Henighan, Brown, Chess, Child,
  Gray, Radford, Wu and Amodei}]{kaplan2020scaling}
Kaplan, J., McCandlish, S., Henighan, T., Brown, T.~B., Chess, B., Child, R.,
  Gray, S., Radford, A., Wu, J. and Amodei, D. (2020) Scaling laws for neural
  language models.
\newblock \textit{arXiv preprint arXiv:2001.08361}.

\bibitem[{Khattak et~al.(2026)Khattak, Patlatzoglou, Barker, Pastika,
  Zeidaabadi, Birdi, Huo, El-Medany, Aggour, Liang et~al.}]{khattak2026data}
Khattak, G.~R., Patlatzoglou, K., Barker, J., Pastika, L., Zeidaabadi, B.,
  Birdi, A.~R., Huo, J., El-Medany, A., Aggour, H., Liang, Y. et~al. (2026)
  Data distribution impacts the performance and generalisability of contrastive
  learning-based foundation models of electrocardiograms.
\newblock \textit{PLOS Digital Health}, \textbf{5}, e0001623.

\bibitem[{Kim(2024)}]{kim2024learning}
Kim, S. (2024) Learning general representation of 12-lead electrocardiogram
  with a joint-embedding predictive architecture.
\newblock \textit{arXiv preprint arXiv:2410.08559}.

\bibitem[{Koscova et~al.(2026)Koscova, Li, Robichaux, Junior, Ghanta, Gupta,
  Rosand, Aguirre, Reinertsen, Song et~al.}]{koscova2026harvard}
Koscova, Z., Li, Q., Robichaux, C., Junior, V.~M., Ghanta, M., Gupta, A.,
  Rosand, J., Aguirre, A.~D., Reinertsen, E., Song, S. et~al. (2026) The
  harvard-emory ecg database.
\newblock \textit{Scientific Data}, \textbf{13}, 516.

\bibitem[{Li et~al.(2025)Li, Aguirre, Junior, Jin, Liu, Zhong, Sun, Clifford,
  Brandon~Westover and Hong}]{li2025electrocardiogram}
Li, J., Aguirre, A.~D., Junior, V.~M., Jin, J., Liu, C., Zhong, L., Sun, C.,
  Clifford, G., Brandon~Westover, M. and Hong, S. (2025) An electrocardiogram
  foundation model built on over 10 million recordings.
\newblock \textit{NEJM AI}, \textbf{2}, AIoa2401033.

\bibitem[{Lin et~al.(2026)Lin, Li, Wu, Chen, Yang and Zhao}]{lin2026self}
Lin, S., Li, Z., Wu, Q., Chen, Y., Yang, Y. and Zhao, H. (2026) A
  self-supervised electrocardiogram foundation model for empowering
  cardiovascular disease prediction and genetic factor discovery.
\newblock \textit{Nature Communications}.

\bibitem[{Liu et~al.(2024)Liu, Wan, Ouyang, Shah, Bai and
  Arcucci}]{liu2024zero}
Liu, C., Wan, Z., Ouyang, C., Shah, A., Bai, W. and Arcucci, R. (2024)
  Zero-shot ecg classification with multimodal learning and test-time clinical
  knowledge enhancement.
\newblock In \textit{Proceedings of the 41st International Conference on
  Machine Learning}, 31949--31963.

\bibitem[{Maleki et~al.(2026)Maleki, Sen, Balakrishnan, Zuber, Gao, Dudeja,
  Thrampoulidis, Zhang, Su, Klusowski et~al.}]{maleki2026high}
Maleki, A., Sen, S., Balakrishnan, S., Zuber, V., Gao, C., Dudeja, R.,
  Thrampoulidis, C., Zhang, A., Su, W., Klusowski, J.~M. et~al. (2026)
  High-dimensional statistics: Reflections on progress and open problems.
\newblock \textit{arXiv preprint arXiv:2605.05076}.

\bibitem[{McKeen et~al.(2025)McKeen, Masood, Toma, Rubin and
  Wang}]{mckeen2025ecg}
McKeen, K., Masood, S., Toma, A., Rubin, B. and Wang, B. (2025) Ecg-fm: An open
  electrocardiogram foundation model.
\newblock \textit{Jamia Open}, \textbf{8}, ooaf122.

\bibitem[{Mehari and Strodthoff(2023)}]{mehari2023towards}
Mehari, T. and Strodthoff, N. (2023) Towards quantitative precision for ecg
  analysis: Leveraging state space models, self-supervision and patient
  metadata.
\newblock \textit{IEEE journal of biomedical and health informatics},
  \textbf{27}, 5326--5334.

\bibitem[{Moody et~al.(2025)Moody, Poitrasson-Rivi{\`e}re, Renaud, Hagio,
  Alahdab, Al-Mallah, Vanderver, Goonewardena, Ficaro and
  Murthy}]{moody2025foundation}
Moody, J.~B., Poitrasson-Rivi{\`e}re, A., Renaud, J.~M., Hagio, T., Alahdab,
  F., Al-Mallah, M.~H., Vanderver, M.~D., Goonewardena, S.~N., Ficaro, E.~P.
  and Murthy, V.~L. (2025) A foundation transformer model with self-supervised
  learning for ecg-based assessment of cardiac and coronary function.
\newblock \textit{NEJM AI}, \textbf{2}, AIoa2500164.

\bibitem[{Na et~al.(2024)Na, Park, Tae and Joo}]{na2024guiding}
Na, Y., Park, M., Tae, Y. and Joo, S. (2024) Guiding masked representation
  learning to capture spatio-temporal relationship of electrocardiogram.
\newblock In \textit{The Twelfth International Conference on Learning
  Representations}.
\newblock \urlprefix\url{https://openreview.net/forum?id=WcOohbsF4H}.

\bibitem[{Obermeyer et~al.(2026)Obermeyer, Schubert, Ross, Mullainathan and
  Lingman}]{obermeyer2026ecg}
Obermeyer, Z., Schubert, A., Ross, J., Mullainathan, S. and Lingman, M. (2026)
  An ecg biomarker for sudden cardiac death discovered with deep learning.
\newblock \textit{Nature}, 1--9.

\bibitem[{Poterucha et~al.(2025)Poterucha, Jing, Ricart, Adjei-Mosi, Finer,
  Hartzel, Kelsey, Long, Rocha, Ruhl et~al.}]{poterucha2025detecting}
Poterucha, T.~J., Jing, L., Ricart, R.~P., Adjei-Mosi, M., Finer, J., Hartzel,
  D., Kelsey, C., Long, A., Rocha, D., Ruhl, J.~A. et~al. (2025) Detecting
  structural heart disease from electrocardiograms using ai.
\newblock \textit{Nature}, \textbf{644}, 221--230.

\bibitem[{Radford et~al.(2018)Radford, Narasimhan, Salimans and
  Sutskever}]{radford2018improving}
Radford, A., Narasimhan, K., Salimans, T. and Sutskever, I. (2018) Improving
  language understanding by generative pre-training.

\bibitem[{Ribeiro et~al.(2020)Ribeiro, Ribeiro, Paix{\~a}o, Oliveira, Gomes,
  Canazart, Ferreira, Andersson, Macfarlane, Meira~Jr
  et~al.}]{ribeiro2020automatic}
Ribeiro, A.~H., Ribeiro, M.~H., Paix{\~a}o, G.~M., Oliveira, D.~M., Gomes,
  P.~R., Canazart, J.~A., Ferreira, M.~P., Andersson, C.~R., Macfarlane, P.~W.,
  Meira~Jr, W. et~al. (2020) Automatic diagnosis of the 12-lead ecg using a
  deep neural network.
\newblock \textit{Nature communications}, \textbf{11}, 1760.

\bibitem[{Shazeer et~al.(2017)Shazeer, Mirhoseini, Maziarz, Davis, Le, Hinton
  and Dean}]{shazeer2017outrageously}
Shazeer, N., Mirhoseini, A., Maziarz, K., Davis, A., Le, Q., Hinton, G. and
  Dean, J. (2017) Outrageously large neural networks: The sparsely-gated
  mixture-of-experts layer.
\newblock \textit{arXiv preprint arXiv:1701.06538}.

\bibitem[{Siontis et~al.(2021)Siontis, Noseworthy, Attia and
  Friedman}]{siontis2021artificial}
Siontis, K.~C., Noseworthy, P.~A., Attia, Z.~I. and Friedman, P.~A. (2021)
  Artificial intelligence-enhanced electrocardiography in cardiovascular
  disease management.
\newblock \textit{Nature Reviews Cardiology}, \textbf{18}, 465--478.

\bibitem[{Somani et~al.(2021)Somani, Russak, Richter, Zhao, Vaid, Chaudhry,
  De~Freitas, Naik, Miotto, Nadkarni et~al.}]{somani2021deep}
Somani, S., Russak, A.~J., Richter, F., Zhao, S., Vaid, A., Chaudhry, F.,
  De~Freitas, J.~K., Naik, N., Miotto, R., Nadkarni, G.~N. et~al. (2021) Deep
  learning and the electrocardiogram: review of the current state-of-the-art.
\newblock \textit{EP Europace}, \textbf{23}, 1179--1191.

\bibitem[{Strodthoff et~al.(2021)Strodthoff, Wagner, Schaeffter and
  Samek}]{strodthoff2020deep}
Strodthoff, N., Wagner, P., Schaeffter, T. and Samek, W. (2021) Deep learning
  for ecg analysis: Benchmarks and insights from ptb-xl.
\newblock \textit{IEEE journal of biomedical and health informatics},
  \textbf{25}, 1519--1528.

\bibitem[{Tian et~al.(2024)Tian, Li, Jin, Wang, Wei, Zhao, Liu, Liu and
  Liu}]{tian2024foundation}
Tian, Y., Li, Z., Jin, Y., Wang, M., Wei, X., Zhao, L., Liu, Y., Liu, J. and
  Liu, C. (2024) Foundation model of ecg diagnosis: Diagnostics and
  explanations of any form and rhythm on ecg.
\newblock \textit{Cell Reports Medicine}, \textbf{5}.

\bibitem[{Wagner et~al.(2020)Wagner, Strodthoff, Bousseljot, Kreiseler, Lunze,
  Samek and Schaeffter}]{wagner2020ptb}
Wagner, P., Strodthoff, N., Bousseljot, R.-D., Kreiseler, D., Lunze, F.~I.,
  Samek, W. and Schaeffter, T. (2020) Ptb-xl, a large publicly available
  electrocardiography dataset.
\newblock \textit{Scientific data}, \textbf{7}, 1--15.

\bibitem[{Wagner et~al.(2022)Wagner, Strodthoff, Bousseljot, Samek and
  Schaeffter}]{PhysioNet-ptb-xl-1.0.3}
Wagner, P., Strodthoff, N., Bousseljot, R.-D., Samek, W. and Schaeffter, T.
  (2022) {PTB-XL, a large publicly available electrocardiography dataset}.
\newblock \textit{{PhysioNet}}.
\newblock \urlprefix\url{https://doi.org/10.13026/kfzx-aw45}.
\newblock Version 1.0.3.

\bibitem[{Xiao et~al.(2023)Xiao, Bai, Yuille and Zhou}]{xiao2023delving}
Xiao, J., Bai, Y., Yuille, A. and Zhou, Z. (2023) Delving into masked
  autoencoders for multi-label thorax disease classification.
\newblock In \textit{2023 IEEE/CVF Winter Conference on Applications of
  Computer Vision (WACV)}, 3577--3589. IEEE.

\bibitem[{Zhang et~al.(2023)Zhang, Saab, Poli, Dao, Goel and
  Re}]{zhang2023effectively}
Zhang, M., Saab, K.~K., Poli, M., Dao, T., Goel, K. and Re, C. (2023)
  Effectively modeling time series with simple discrete state spaces.
\newblock In \textit{Proc. Int. Conf. Learn. Representations}.

\bibitem[{Zhou et~al.(2025)Zhou, Diao, Huo, Liu, Sun, Fan and
  Zhao}]{zhou2025enhancing}
Zhou, Y., Diao, X., Huo, Y., Liu, Y., Sun, Z., Fan, X. and Zhao, W. (2025)
  Enhancing automatic multilabel diagnosis of electrocardiogram signals: A
  masked transformer approach.
\newblock \textit{Computers in Biology and Medicine}, \textbf{196}, 110674.

\bibitem[{Zhou et~al.(2026)Zhou, Yang, Fan and Zhao}]{zhou2025bridging}
Zhou, Y., Yang, Y., Fan, X. and Zhao, W. (2026) Bridging performance gaps for
  ecg foundation models: A post-training strategy.
\newblock \textit{arXiv preprint arXiv:2509.12991v2}.

\end{thebibliography}

\end{document}